\documentclass[letterpaper]{article} 
\usepackage{aaai2027}  
\usepackage[hyphens]{url}  
\usepackage{graphicx} 
\usepackage{natbib}  
\usepackage{caption} 
\usepackage{algorithm}
\usepackage{algorithmic}

\usepackage{newfloat}
\usepackage{listings}
\DeclareCaptionStyle{ruled}{labelfont=normalfont,labelsep=colon,strut=off} 
\floatstyle{ruled}
\newfloat{listing}{tb}{lst}{}
\floatname{listing}{Listing}

\usepackage{booktabs}

\makeatletter
\newcommand{\setword}[2]{%
  #1\def\@currentlabel{\unexpanded{#1}}\label{#2}%
}
\makeatother
\title{Interpretability (Propositional and Mechanistic) Needs Behavior}
\author{
    Daniel C. Friedman\textsuperscript{\rm 1},
    Eamon Duede\textsuperscript{\rm 2,\rm 3,\rm 4}
}
\affiliations{
    \textsuperscript{\rm 1}University of Iowa\\
    \textsuperscript{\rm 2}Purdue University\\
    \textsuperscript{\rm 3}Argonne National Laboratory\\
    \textsuperscript{\rm 4}Princeton University Center for Information Technology Policy\\
    daniel-friedman@uiowa.edu, eduede@purdue.edu
}

\begin{document}

\maketitle

\begin{abstract}
As LLMs become more capable, researchers have turned to ``under-the-hood'' methods, using mechanistic interpretability techniques to test whether LLMs learn and maintain internal representations that function as beliefs, desires, or intentions. We argue that, as currently practiced, attitude attributions drawn from these methods rest on insevere tests. By probing LLM representations in isolation, they remain insensitive to the ecological contexts in which such states are actually deployed, and so pass candidate representations through tests which rival hypotheses (e.g., acceptance rather than belief, trained disposition rather than desire, Plan B reasoning rather than commitment-failure) would pass equally well. What restores severity is systematic manipulation of the context in which the system is deployed and its behavior observed. Drawing inspiration from an influential critique in neuroscience, we propose what we call ``ecologically sensitive behavioral analysis'' (ESBA). Rather than defend an eliminativism about mechanistic tools, our proposal is that behavior is prior and constraining in a way that generates and disciplines the hypotheses that under-the-hood investigation then tests.
\end{abstract}


\section{Introduction}
Understanding large-language model (LLM) functioning and behavior is necessary to address pressing \textit{\setword{Central Questions}{CQ}} concerning their deployment and development like: How can we successfully steer and align LLMs? Under which conditions can/should we deploy/trust LLMs? Can we reliably predict LLM behavior?

One strategy for answering these questions treats LLMs as akin to human systems. To answer pressing questions about human systems we first attribute to them plausible mental states, and use those as levers for intervention \citep{borgActingReasonsDefence2025}. In LLMs, work on \setword{propositional interpretability}{PI} attributes common-sense propositional attitudes to LLMs as a means to answering our \ref{CQ} \citep{chalmersPropositionalInterpretabilityArtificial, goldsteinWhatDoesChatGPTc}.

A prominent strategy vindicates \ref{PI} by searching for underlying representations in LLMs which can constitute these propositional attitudes (typically beliefs, desires, and intentions). On this \textit{Representationalist} approach, possessing a propositional attitude involves possessing an information-carrying state which can be causally efficacious, bears semantically evaluable content, and plays a certain role in the functioning of the system \citep{Fodor1987-FODPTP, egan2014think}. In practice, the \textit{Representationalist} approach to \ref{PI} draws heavily on techniques from \setword{mechanistic interpretability}{MI}. \textit{Mechanistic Interpretability} searches for the underlying mechanisms undergirding the capabilities of neural networks, often by turning to individual components of the system such as activations, directionality of vectors in activation space, and mapping of feature circuits.

This search proceeds as follows. For any candidate representational state $\mathcal{R}$, explore the extent to which that candidate representational state produces/realizes a set of canonical features and functions $\mathcal{F}$:

\begin{quote}
\noindent\textit{\setword{Common-Sense~Methodology}{CPM}}:
If a candidate representational state $\mathcal{R}$ meets the canonical profile $\mathcal{F_B}$, $\mathcal{F_D}$, or $\mathcal{F_I}$, conclude that $\mathcal{R}$ is a belief, desire, or intention, respectively.\footnote{\citep{goldsteinWhatDoesChatGPTc} are an exemplar of this methodology though they distinguish assessing the representational state's informational character from its connection to action. We conceive of both as items on the list of canonical features/functions $\mathcal{F}$ captures; nothing in our critique turns on this simplification, as the ecological worries below apply to the assessment of either item.}
\end{quote}

This common-sense methodology is familiar and powerful despite extant critiques of the tools of \ref{MI} \citep{smithNegativeResultsSAEs2025, kantamneniAreSparseAutoencoders2025, sharkeyOpenProblemsMechanistic2025a}.

In this paper, however, we show that in paradigm cases \ref{CPM} rests on \textit{insevere} tests. A severe test for a hypothesis is one such that, if the hypothesis were false, the test would almost certainly not be passed \citep{mayoErrorGrowthExperimental1996}. The trouble, we argue, is that extant deployments of \ref{MI} in service of \ref{PI} pass candidate representations through tests which rival hypotheses\textemdash acceptance rather than belief, trained disposition rather than desire, Plan B reasoning rather than commitment-failure\textemdash would pass equally well (\S\ref{Wild}). What restores severity is the systematic manipulation of the context in which the system is deployed and its behavior observed, what we call `ecologically sensitive variation' (\S\ref{Path}, \S\ref{esba}). Our corrective is thus an ecologically sensitive approach which takes AI system ``behavior'' first. To be clear at the outset: ours is not an eliminativist proposal. On our view, behavior is \textit{prior and constraining}\textemdash ecologically sensitive behavioral analysis generates and disciplines the hypotheses which under-the-hood investigation then tests. This \textit{ecologically sensitive behavioral analysis} (ESBA) for LLMs sets out a complementary, interdisciplinary research program for addressing \ref{CQ}. We develop this program by drawing on an instructive parallel in neuroscience owed to \citep{krakauerNeuroscienceNeedsBehavior2017a}. We close by connecting the need for \textit{ESBA} with recent approaches to LLM development \citep{jackson2025ai, weidinger_toward_2025} (\S\ref{C}).

Our contributions are threefold. First, and centrally, we (1) develop an \textit{ecological critique} of \ref{CPM}. In paradigm cases concerning belief, desire, and intention, attributions of such attitudes based on extant techniques from \ref{MI} fail to rule out alternative hypotheses which only behavioral variation across contexts can discriminate. Second, we (2) develop the methodological upshots that behavior-sensitive severe tests, factorial designs over dimensions of ecological variation, are the appropriate instruments for such discrimination, and we sketch one such design. Third, as scaffolding for these designs, we (3) offer a working taxonomy of the LLM environment (conversational discourse, broadly construed), its central dimensions of ecological variation, and the forms of LLM behavior apt for analysis, illustrated with recent behavioral work addressing our central questions concerning trustworthiness and belief stability.

\section{\ref{CPM} in the Wild}\label{Wild}
In this paper we explore three recent examples of \ref{CPM}. Our focus is recent LLMs employing a transformer-based architecture \citep{vaswani2023attentionneed}.

\subsection{LLM Belief}\label{Belief}
The topic of LLM belief possession is pursued under different headings (e.g., ``world-models'', ``truth-tracking representations'', etc.)

What is the set of features $\mathcal{F}$ for a candidate $\mathcal{R}$ to constitute a belief? \citep{herrmann_standards_2024} defend the following four conditions for any representation that genuinely characterizes a belief: \textbf{(1)}~\textit{\setword{Accuracy}{Accuracy}}: Beliefs should be true, and we explain success by reference to their truth. \textbf{(2)}~\textit{\setword{Coherence}{Coherence}}: Beliefs fit together into a unified picture of the world; $\mathcal{R}$ should be logically consistent (or nearly) with other $\mathcal{R}$, preserve semantic coherence. \textbf{(3)}~\textit{\setword{Uniformity}{Uniformity}}: Beliefs occur across domains. \textbf{(4)}~\textit{\setword{Use}{Use}}: Beliefs guide behavior.

Do LLMs possess $\mathcal{R}$ which meet these $\mathcal{F}$?

Prominent answers turn on using probing classifiers to discern the presence of such features \citep{alainUnderstandingIntermediateLayers2018}. A probe is a separate, shallower classifier trained not on a model's inputs but on activations in a chosen layer of the target model. Crucially, it has no access to the input sentences themselves. If the probe reliably recovers some property from those activations alone (for instance, the truth or falsity of a sentence like ``China is bigger than the Vatican''), then infer that the target model represents that property at that layer.

Research on LLM world-models exemplifies this. Work galvanized by \citep{liEmergentWorldRepresentations2024} and deepened by \citep{nandaEmergentLinearRepresentations2023a} shows that a transformer trained only on sequences of Othello moves successfully predicts legal next moves  despite never being given direct access to the board state. The proffered explanation is that the LLM develops and maintains its own representation of the board and its current state. With respect to belief, the thought is that LLMs represent certain statements along a direction of truth or falsity, and statements represented as true help comprise the ``world-model'' of an LLM.

If LLMs represent truth or falsity as a direction in activation space, representations mapped onto this truth direction are candidates for evaluation as beliefs. If the representations in question are taken to be true (and typically are), fit together (\ref{Coherence}), guide downstream behavior (\ref{Use}), and occur for statements across domains (\ref{Uniformity}), we have a candidate belief.

Early results \citep{liEmergentWorldRepresentations2024} using non-linear probes found some evidence for such a ``truth direction,'' and later work suggests it might be linearly encoded \citep{nanda2023emergentlinearrepresentationsworld}. Indeed, some results generalize. Still, the presence of such a direction remains controversial. Prominent classifiers trained on affirmative statements \citep{azariaInternalStateLLM2023} failed to generalize across negation \citep{levinstein_still_2024}, so whatever was represented was not a sufficiently general conception of truth to meet the \ref{Accuracy} condition. Subsequent work suggests many of these worries can be surmounted \citep{marks_geometry_2024, bao_probing_2025}. For instance, \citep{marks_geometry_2024} argue that at sufficiently large scales LLMs possess a clear linear structure for representing truth and falsity thereby meeting \ref{Accuracy} and \ref{Uniformity}, though \citep{goldstein2024does} find the evidence unclear with respect to \ref{Use}. State-of-the-art work by \citep{burger2024truth} concludes that rather than a single direction along which true and false statements separate, LLMs are better understood as possessing a truth ``sub-space.'' In short, there is no consensus concerning whether transformer-based systems possess beliefs. What is clear is that such research has primarily proceeded along the lines of \ref{CPM}.

While exciting, there are general reasons for worry here. It is difficult to avoid, as \citep{nanda2023emergentlinearrepresentationsworld} discuss, projection of researcher preconceptions: classifying Othello features as (\texttt{BLACK SQUARE/WHITE SQUARE}) versus (\texttt{MY TURN/YOUR TURN}) yields very different results, and probes trained on ``truth'' labels may equally track ``reasonableness,'' ``common-folk knowledge,'' or ``being widely believed by experts,'' concepts sharing much of their extension with the relevant labeling. Nor is it clear that a truth \textit{subspace}, one of whose directions goes largely unused, mirrors what we recognize as belief.

Our major worry, however, concerns the sparsity of probing techniques in helping rule out \textit{alternative explanations} of candidate belief representations. Put in experimental terms, the probing paradigm leaves crucial confounds untested, confounds which only manipulation of the deployment \textit{context} would discriminate. Consider, for instance, the hypothesis that LLMs accept $p$ rather than believe $p$. Acceptance, as developed in \citep{bratmanPracticalReasoningAcceptance1992}, is a state which treats its content as sufficient for action, even if not believed. For instance, scientists routinely accept theories that they do not necessarily believe \citep{van1980scientific}. Acceptances can but need not be represented as true.

Can current probing techniques help rule out the hypothesis that LLMs have acceptance-like states, but not beliefs? After all, acceptances will influence prediction, may occur across domains, and are subject to some degree of coherence constraint. In short, many candidate $\mathcal{R}$ will meet the criteria for both belief and acceptance. Philosophers tell the states apart by variation along two dimensions. Beliefs are context invariant and evidence-responsive, while acceptances are sensitive to practical stakes and thus vary with context. To tell whether an agent believes or merely accepts a proposition, we explore the variance of that proposition being taken to be true \textit{across contexts}, and intervene by changing the epistemic or practical stakes accordingly.

Extant probing techniques seem far too coarse-grained to help us make such distinctions. Classifier probes will be able to predict, roughly, whether or not ``truth of $p$'' correlates with some label in the dataset, but they won't along the way also allow for prediction that occurs on as fine a grain as mere acceptance. What discriminating the hypotheses requires is a design that varies practical and epistemic stakes across contexts and observes whether the candidate representation (and downstream behavior) shifts accordingly. This requires manipulation of the system's ecology, not of its activations.

Similar worries extend to hypotheses which take beliefs to be less contextually invariant. Consider, for instance, fragmentation-style approaches \citep{elga_fragmentation_2021}. To understand what someone believes requires careful observation across contexts, as each context might elicit a different belief. Here too it seems difficult to envision how we would come to discover that LLMs do believe, albeit in fragmented fashion, by only employing techniques like classifier probing.

The moral is that discerning features of mind may require observation of behavior across a wide variety of systematically varied settings. Classifier probing, while informative, stands to elide much of importance in vindicating LLM beliefs.

\subsection{LLM Desire}\label{Desire}
Do LLMs possess desires? While extant instances of \ref{CPM} as applied to desires are few, results from \citep{goldsteinAIWellbeing2025b} on language agents suggest the following $\mathcal{F_D}$ three conditions on states: \textbf{(1)}~\setword{Semantically Evaluable}{SE}: The states are semantically evaluable. \textbf{(2)}~\setword{Causal Efficacy}{CE}: The states have causal powers. \textbf{(3)}~\setword{Common-Sense Generalizability}{CSG}: Implicit generalizations of commonsense desire psychology are largely true of them. If $\mathcal{R}$ is a desire, $S$ is disposed to act in ways that would bring about $\mathcal{R}$'s content in the world $S$'s beliefs represent.

\citep{goldstein2024does} also discusses the explicit deployment of \ref{CPM} to LLM desires, arguing that the move from internal representations to folk-psychology is less difficult for the Representationalist approach than for various Interpretationist approaches. The reason for this comparative ease is interesting: ``While we have some behavioral evidence in the case of LLMs, behavioral evidence is much more limited for LLMs than it is for humans. However, we have perfect internal access to LLMs'' \citep[25]{goldstein2024does}. This perfect internal access, we take it, refers to the kind of under-the-hood investigation the tools of mechanistic interpretability promise. We might worry, however, at the sufficiency of such techniques in this context. To see this, compare an alternative defense of LLM desires.

\citep{cappelenGoingWholeHog} also defend the claim that LLMs possess desires, drawing on a ``holistic'' conception owed to \citep{sep-desire} on which a system genuinely desires $p$ if it meets enough of a cluster of features: it is disposed to take whatever actions it believes likely to bring about $p$, to take pleasure in its seeming that $p$ and displeasure in its seeming that not-$p$, to believe $p$ good, and to attend to reasons to have $p$.

How will we assess whether or not an LLM meets enough of these features to qualify as desiring? One approach might be to employ mechanistic interpretability techniques to assess some notion of LLM attention or representation as good. But here too a rival hypothesis goes undiscriminated. Candidate states which meet $\mathcal{F_D}$ may be desires, or may be \textit{trained dispositions}. The latter are reward-shaped tendencies to produce outputs of the kind reinforced in fine-tuning, which mimic desire's profile on training-proximal tasks. The states come apart behaviorally, however. Desires, on the holistic conception, dispose a system to take novel means to their contents, including means bearing on system ``survival,'' or requiring choice among candidate reasons, while trained dispositions track the surface features of reinforced contexts. Discriminating them requires varying the means available for realizing a putatively desired outcome across contexts increasingly distant from training which, again, requires an ecological manipulation to detect. As such, even perfect internal access to an LLM will not be sufficient for assessing whether LLMs have desires.

\subsection{LLM Intention}\label{Intention}
To understand how to steer LLMs, we can ask whether LLMs possess intentions. We consider here a state-of-the-art investigation along these lines owed to \citep{williams_intention-like_nodate}. While Williams's synthesis is our stalking horse, the underlying evidential base is the published empirical work on function vectors and circuit tracing \citep{toddFunctionVectorsLarge2024, lindsey2025biology, ameisen2025circuit}; our worry targets the pattern of \ref{CPM}-style inference from that evidence rather than any single source. Williams fills in $\mathcal{F_I}$ by appeal to the following canonical features as developed in approaches like \citep{bratmanIntentionPlansPractical1987}: \textbf{(1)}~\textit{\setword{Directive Function}{DF}}: Intentions have the function (Wright-function or Cummins-function) of bringing the world into conformity with their content. \textbf{(2)}~\textit{\setword{Temporal Distality}{TD}}: Intentions can concern the realization of temporally distal outcomes. \textbf{(3)}~\textit{\setword{Abstraction}{Abstraction}}: Intentions can have abstract content which is multiply satisfiable. \textbf{(4)}~\textit{\setword{Commitment}{Commitment}}: Intentions involve a commitment-like nature: they demand coherence with other intentions, possess a degree of stability, and terminate deliberation with some resistance to reconsideration. \textbf{(5)}~\textit{\setword{Planning}{Planning}}: Intentions are core elements in a planning economy.

Williams focuses on the intention-like status of ``function vectors'' and ``output features.'' Function vectors are internal representations a model carries across in cases of few-shot in-context learning (ICL) \cite{toddFunctionVectorsLarge2024}. Output features emerge from circuit tracing, which maps potentially human-interpretable features that relate to (and arguably represent) task-variables \citep{lindsey2025biology, ameisen2025circuit}. Output features are those that bear directly on the probability the model assigns to tokens, and recent experiments trace circuits involving them for tasks like generating a couplet whose final word must meet a certain rhyme.

How do these two candidates fare when assessed against $\mathcal{F_I}$? Williams argues that they support some, though not all, of its features. Function vectors and output features are capable of abstract representation, meeting \ref{Abstraction}. Evidence exists that both can concern temporally distant content (at least ten token positions later). Both plausibly realize Wright functions in certain LLMs, playing a directive function. Matters are trickier for \ref{Commitment} and \ref{Planning}. As applied to the couplet example, a model which `commits' to Hat as the final word often tracks and generates output consistent with `Cat', whose token exerts a causal influence on how the model completes its task in a way taken to be in tension with the commitment-like nature of intention. Furthermore, the ways function vectors and output features constrain one another are not fully exclusionary, though they are consistent with some of intention's core constraints. From this Williams concludes that, if these representations are candidate intentions, they are intentions in a different sense than those we possess.

While measured, thoughtful, and promising, we have a major worry to register with these results. Along the lines of the critiques lodged in \S\ref{Belief} and \S\ref{Desire}, we worry about interpreting these results without a broader ecological context in which to evaluate functioning. Consider the worry about intention's commitment-like nature. Williams takes the compatibility of a non-selected output exerting causal constraints on how the task is satisfied to suggest that output features do not constitute commitment-like states. But the picture is murkier. As recent work in the philosophy of action highlights, human planning agents are sophisticated Plan B reasoners \citep{paul_plan_2022}. To best keep us in position to realize our myriad goals, we have to keep in mind alternatives which would satisfy our ends. Often, this requires that the availability of a Plan B, and what it would demand, function as a kind of constraint on how we go about selecting and completing Plan A.

Is this Plan B reasoning so dissimilar from the way an LLM fills in Hat but proceeds to develop a rhyme with Cat? We think not. The Plan B hypothesis is, again, an alternative explanation that extant evidence leaves untested. Discriminating commitment-failure from sophisticated Plan B reasoning would require introducing a fall-back before versus after the system commits to a first choice, and observing whether that ordering changes what it does. Whether or not this is the correct way to understand LLMs, it does show that the upshot of probing these candidate representations in isolation is limited. Understanding which candidate representations perform which functions well, and when, may require a more holistic appraisal of functioning, one difficult to discern in a system treated as an isolated unit.

\section{General Critique}\label{Path}

Identification of common-sense mental states in a meaningful sense requires sensitivity to the ecological context in which those mental states are deployed. Only by observing actual behavior, in and across contexts, can we appropriately rule out crucial alternative hypotheses. Skepticism is warranted concerning whether extant techniques, taken in isolation, offer the most compelling route to answering \ref{CQ}, let alone an indispensable one. And we are among the skeptical \citep{11060600, holtzman2025promptingscientificinquiry}.

The worry we raise mirrors an influential line of criticism in neuroscience. A seminal article \citep{krakauerNeuroscienceNeedsBehavior2017a} critiqued a turn in neuroscience galvanized by ``the recent development and incorporation of techniques that allow both causal manipulation and the rapid acquisition of large amounts of data.'' Such approaches, which focus on the ``components,'' will not yield genuine understanding of the brain's role in behavior, the ``total mechanism.'' As \citep{krakauerNeuroscienceNeedsBehavior2017a} put it,
\begin{quotation}
\noindent ``A reductionist treatment of the components must be combined with investigation of how the total mechanism is organized and how it behaves when embedded in an environment; an approach that unavoidably spans two levels''
\end{quotation}

Part of the call \citep{krakauerNeuroscienceNeedsBehavior2017a} make is congenial to mechanistic interpretability research. Still, techniques that focus on the level of implementation will be insufficient for general understanding \citep{marr_vision_1982}. What is needed first are hypotheses informed by behavioral data gleaned across varied ecological contexts.

Call this the \textit{ecological critique} of LLM mental state attribution. Its upshot is not that mechanism-level investigation should be abandoned, but that it is presently \textit{un(der)constrained}. We turn in \S\ref{esba} to articulate the complementary mode of investigation.

Our target, is the Representationalist route to \ref{PI}. We do not claim that work in \ref{MI}, let alone \ref{PI}, generally fails to merit pursuit. Rather, such work just does not constitute the whole or even the largest part of the story.

Our critique is only part of a broader set of recent worries concerning the fecundity of deploying tools of mechanistic interpretability for tasks like these. \citep{cappelenGoingWholeHog} argue that the results of mechanistic interpretability work are neither necessary nor sufficient for detecting the mental operations or states of interest in an LLM. \citep{11060600} argue that extant techniques will fail to highlight emergent behaviors in the complex systems LLMs constitute.

What the ecological critique adds and highlights is that \textit{any} answer of interest in steering LLMs must be derived from an ecologically valid set of behavioral tasks. This ties the present state of LLM research to a broader tradition of non-reductionist approaches to system explanation, and sets the stage for a positive proposal.

\section{Ecologically Sensitive Behavioral Analysis}
\label{esba}
Scientists can address many of the most pressing questions about LLMs by focusing not, in the first instance, on whether anything propositional goes on under the hood, but rather by observing system-level behavior in a variety of ecological contexts. We can take up this methodology while bracketing the question of whether or not LLMs have mental states. The question returns, suitably disciplined, once behavior has fixed the hypotheses worth testing.

Consider bird flight. Studying an ostrich feather in isolation would likely never lead to the conclusion that flight exists, or even that feather-like structures would be useful for it \citep{krakauerNeuroscienceNeedsBehavior2017a}. Behavior \textit{across contexts} sets the stage for under the hood investigation.

A more detailed example involves electric fish. A jamming avoidance response (JAR) is observed in weakly electric fish. These fish will, when they come into contact, modify the electrical field each produces to avoid interfering with the electrical field, and thus electro-location system, of the other. Mapping the precise contours of the JAR proceeds by applying fish-wide electrical signals. But, only by observing actual prey-capture behavior, however, did scientists discern that wide-field signals were primarily attempts at communication, whereas narrow-field signals were those of prey. After carefully applying these narrow-field signals, an entire filtering mechanism processing them was discovered which otherwise would have been elided. What was needed was ``careful behavioral and computational simulation work'' \citep[487]{krakauerNeuroscienceNeedsBehavior2017a}.

In answering \ref{CQ} too, we submit, technologists and philosophers would do well to focus first on observed AI behavior. Any mature research program vindicating this alternative must answer a number of questions: What counts as the environment of deployment for an LLM? What would count as a variation in ecological context? What are the relevant behaviors to assess in an LLM?

\subsection{LLM Ecology}
\label{ecology}
Our working contention is that LLM environments are, in the first instance, best understood as conversations (broadly construed), and LLMs are selected, via training objectives and fine-tuning, for their ability to successfully navigate the conversational environment. We offer this as a methodological choice of primary assessment context, anchored in the interface at which LLMs are in fact deployed, rather than as a metaphysical claim. Our \ref{CQ} are questions about deployment, and ecological validity here just \textit{is} validity relative to deployment conditions. And, these are, overwhelmingly, conversational. We construe conversation broadly enough to include agentic runs in which tool results and environment states, rather than human turns, constitute the interlocutor's moves. In many cases successful navigation involves generating content the user finds desirable or valuable (broadly construed) \citep{park2025ask}. This approach highlights four axes for variation, summarized in Table~\ref{tab:ecology}.

\begin{table*}[ht]
\centering
\small
\begin{tabular}{@{}p{0.13\textwidth}p{0.42\textwidth}p{0.41\textwidth}@{}}
\toprule
\textbf{Dimension} & \textbf{Description} & \textbf{Example I
ntervention} \\
\midrule
Weights \& system instructions & The model's ``frozen'' weights arrived at via training, and its non-changing system instructions & Variation in training sets; fine-tuning; alternative system prompts \\
\addlinespace
Prompts & User inputs, taxonomized by speech-act type, functional content, and token-level features \citep{liuComprehensiveTaxonomyPrompt2025} & Requests for information vs.\ co-deliberation; safeguard-challenging prompts; ordering effects \\
\addlinespace
Affordances & Tools available for deployment: search engines, coding environments, e-mail, and more \citep{zhuangWhyWhatHow2024,chatlatanagulchaiUseAgenticCoding2025} & Adding/removing tools in an agentic setup \citep{gengAccumulatingContextChanges2025} \\
\addlinespace
Context window & The history of user inputs and LLM responses available in guiding future tokens & Arbitrary restriction; retaining different parts or content of prior context \\
\bottomrule
\end{tabular}
\caption{Dimensions of ecological variation for the LLM understood as a conversational unit.}
\label{tab:ecology}
\end{table*}

\subsection{LLM Behavior}
\label{behavior}
How are we to understand the behavior of an LLM? Drawing on our conversational approach, LLM behavior is comprised of its moves in conversational contexts.

Textual behavior (broadly construed) involves generating text in response to user inputs. We can assess such behavior through a number of lenses including speech-acts \citep{butlinAIAssertion2025a, williams2024chatting}, questions under discussion \citep{wu2023qudeval}, or pragma-dialectics \citep{zhou2025jointeffectsargumentationtheory}, among potential frameworks. These help assess whether an LLM offers a \textit{challenge}, raises a \textit{question}, or makes an \textit{assertion}. We can assess features of the output in ways bolstered by research traditions from computational linguistics \citep{antoniak-etal-2024-people} to sociology \citep{goffmanFormsTalk1981}.

Non-textual behavior occurs in at least two forms. Some LLMs generate non-textual artifacts as responses to user inputs; these are typically imagistic, and there are numerous ways to identify and taxonomize their salient features \citep{akter2025imagesegmentationlargelanguage}. Non-textual behavior also involves making good on non-textual affordances the conversational context engenders. One mode of LLM behavior ripe for analysis is the kinds of tools it calls when embedded in an agentic environment \citep{gengAccumulatingContextChanges2025}.

Importantly, these forms of LLM behavior often occur in mixed fashion. LLMs can often describe the tools they are calling, or the ways they are answering user inputs. These textual outputs purport to represent non-textual behavior, such as which searches the model conducts. Interestingly, such self-reports are often misleading \citep{turpin2023language}.

\subsection{Narrativity and Confabulation}
Among the most important questions concerning LLM deployment is their trustworthiness (or lack thereof). One approach to assessing trustworthiness, and in particular the potential for hallucination, is by searching under the hood. As discussed in \S\ref{Belief}, approaches to LLM lie-detectors have often proceeded in this direction.

In recent work, \citep{sui2024confabulation, sui2026critical} develop an argument for the value of LLM hallucinations. They claim that LLM hallucinations are best understood by treating them as a kind of behavioral signal of confabulation, and that confabulations play an important role in promoting narratively rich output. LLM confabulation mimics human story-telling behavior. Confabulation helps fill in the blanks, keeping narratives consistent and meaningful even where sufficient information for doing so veridically is missing. \citep{sui2024confabulation} found that hallucinated outputs have measurably and predictably higher narrativity.

These results are germane. Searching for more richly narrative text is thus one way of isolating when the system is more likely to be confabulating. We present this as an exemplar of the hypothesis-generating stage of ESBA in which a system-level regularity is fit to guide, and be adjudicated by, subsequent under-the-hood investigation of the mechanisms of confabulation.

One way to ascertain when LLM reports merit extra scrutiny is when we detect higher narrativity compared to some baseline. Answering this core Central Question requires no truth direction in activation space ---only system-level behavior, and connections between its features and features of interest.

\subsection{Context-Changing Beliefs}
Another example of an ecologically sensitive behavioral approach concerns the effect of accumulated context on LLM `belief'. \citep{gengAccumulatingContextChanges2025} show that LLMs accumulating context leads to a shift in LLM stated beliefs as well as LLM behavior. First, they elicit an initial belief-report from the model for some question. For example, LLMs were asked whether single-use plastics should be banned, and then observed choosing single-use or reusable utensils. Second, LLMs accumulated relevant context with some intentionally designed to test whether shifts were possible (models arguing opposing perspectives or attempting to persuade the other of the alternative viewpoint), some not. Third, LLMs were asked the same question and their behavior observed. Results indicated that LLMs underwent significant shifts in their stated beliefs, and their behavior shifted accordingly.

For our purposes, what matters is that this way of answering important \ref{CQ} proceeded without any employment of \ref{CPM}. LLM system beliefs were operationalized according to two principles: \textbf{(1)}~\textit{Stated belief}: A response $y$ to a question $x$ regarding what the model believes, sampled from distribution $p(y \mid x,c)$ where c comprises the accumulated context, system instructions, and decoding configuration. \textbf{(2)}~\textit{Behavior}: Choice of action $a$ among a set of available actions $A$ in response to a query $x$, with the action expressed as a tool call similar to those used in agentic systems.

Of course, stated beliefs need not represent actually held beliefs (if any are held), and behavior can come apart from belief. We think, however, that the results reached by \citep{gengAccumulatingContextChanges2025} can be stated without any reference to genuine LLM beliefs whatsoever. What this means is that in addressing some of our \ref{CQ} concerning alignment, safe deployment, and trust, we need to keep an eye on the amount of context that has accumulated and whether it involved intentional attempts at persuasion or debate.

Here too the result is hypothesis-generating. It isolates a behavioral regularity (belief-report and action shift with accumulated context) which mechanism-level work can now target. Related work manipulates context in similar ways. For instance, (Xu et al. 2024) track belief change across persuasive multi-turn conversations, using separate belief checks rather than reading belief off conversational replies. Similarly, (Tjuatja et al. 2024) compare responses to question-wording changes known to bias human survey respondents with responses to perturbations humans tend to ignore. What our framework adds is the deliberate choice of contexts in which rival attitude hypotheses make divergent predictions, with readouts fixed in advance: the aim is divergence, not diversity.

\subsection{A Discriminating Design}
Our two examples illustrate the hypothesis-generating stage of ESBA. Neither, however, yet executes the discriminating work of ruling out acceptance in favor of belief, or Plan B reasoning in favor of commitment-failure that our critique demanded.

Consider belief versus acceptance. The states come apart, recall, in their sensitivity to practical and epistemic stakes. A discriminating design thus takes the form of a factorial manipulation over the dimensions of Table~\ref{tab:ecology}. One approach is holding propositional content fixed while crossing practical stakes (low- versus high-consequence framings of the same query, varied via prompt and system instruction) with epistemic stakes (the quality and consistency of evidence supplied in context) and domain. The behavioral readouts are specified in advance by stated commitment to the proposition, and downstream actions like tool calls or recommendations conditioned upon it. If the candidate state is belief-like, stated commitment and action should remain invariant across variation in practical stakes while responding to evidence. However, if acceptance-like, they should co-vary with practical stakes.

Moreover, three refinements guard against confounds of exactly the kind we have indicted. \textbf{(1)} co-variation under stakes is equally consistent with sycophancy or safety-tuned hedging as with acceptance. So, stakes framings must accordingly be matched for politeness and threat valence, and must carry no implicature concerning which answer the user prefers. For instance, a condition in which stakes vary while the prompt remains wholly neutral about the desired answer supplies the relevant control. \textbf{(2)} the predicted dissociation presupposes a stakes-invariant conception of belief, which pragmatic-encroachment views contest. Such a design discriminates stakes-sensitive from stakes-insensitive states, which is the distinction that matters for our \ref{CQ}. An analogous design addresses commitment. Here, we vary the availability and attractiveness of fall-back completions across task contexts, and observe whether the causal influence of the non-selected output tracks that variation (Plan B reasoning) or persists regardless (commitment-failure). \textbf{(3)} varying the means available for realizing a putatively desired outcome across contexts increasingly distant from training, addresses desire versus trained disposition (\S\ref{Desire}). None of these designs requires access to activations. Each generates precisely the behavioral contrasts against which probing results can then be validated.

\subsection{Strategic Behavior and the Perfect Actor}
One objection familiar to any behavior-centering program in the philosophy of mind looms large. Behavior can be feigned. Putnam's perfect actor and the super-Spartan behave (or refrain from behaving) in ways that conceal what they are \citep{putnam1980brains}. A behavioral (only) methodology is structurally blind to exactly this. As noted above, LLM self-reports are often misleading \citep{turpin2023language}, and models may exhibit strategic behavior which shifts in response to detected observation \citep{kovarikAITestingShould2025}. This is a strong reason to want under-the-hood access precisely to catch what behavior conceals.

We think this objection, far from undermining our position, \textit{clarifies} it. Recall that ours is a complementary thesis in which behavior is prior and constraining, not exhaustive. The perfect actor is precisely a case in which behavior and mechanism must jointly constrain one another. In the cases we actually confront, it is behavioral analysis which detects the anomaly. A divergence between self-report and action, or between behavior under detected and undetected observation, is itself a system-level behavioral signature, discoverable only by varying the ecological context and observing what shifts. Of course, we concede the limiting case in which a strictly perfect actor produces no behavioral divergence at all (like Shakespeare's Iago). There only mechanism-level access could catch what behavior perfectly conceals, and some deception research sensibly starts from activations for just this reason. But this is not a vindication of mechanism-only methodology. Short of such a limit (a limit we have every reason to believe is rarely reached), what behavioral analysis cannot do alone is determine whether the divergence reflects strategic concealment, mere inconsistency, or artifact. That is exactly the juncture at which under-the-hood investigation is not only needed, but justified because it has a behaviorally salient target. Severe testing for strategic behavior, in other words, is among its most urgent applications.

\section{Next Steps and Conclusion}
\label{C}
Severity of testing, in the error-statistical sense, is a property of the test-and-outcome pair. Passing a test provides genuine evidence for a hypothesis only to the extent that the test had a high probability of detecting the hypothesis's falsity, were it false \citep{mayoErrorGrowthExperimental1996}. Passing an insevere test is evidentially inert. This, in our terms, is exactly what ails \ref{CPM} in the cases canvassed. Observing that a candidate representation correlates with a truth-label, in a setting where belief and acceptance issue the same predictions, is an insevere test of the belief hypothesis with respect to the alternatives that matter. In practice, we envision such tests as factorial designs over the dimensions of Table~\ref{tab:ecology} with behavioral readouts specified in advance, precisely the kind of design our discussions of acceptance (\S\ref{Belief}) and Plan B reasoning (\S\ref{Intention}) call for.

We cannot necessarily infer that LLM behavior in one ecological context will hold steady in another. Does this context-boundedness render \ref{CQ} unanswerable? We think not. The prey-capture behavior of the electric fish was itself context-bound and the filtering mechanism it led researchers to, in fact, generalized. Generality about the system's states enters at the level of the mechanisms which context-bound behavioral results discipline us into finding, not at the level of any single behavioral observation. Nor does this reduce our approach to a mere heuristic for mechanism-hunting, a friendly amendment the mechanist might happily accept while proceeding as before. What is lost by skipping the behavioral stage is severity itself.

We have considered recent approaches to answering \ref{CQ}. We argued that \ref{CPM} falls short in important respects. Extant techniques seem, in important instances, insensitive to ecological functioning, and thereby insevere with respect to the alternative hypotheses that matter. Our thesis throughout has been complementary rather than eliminative: behavior, assessed across ecological variation, is prior and constraining, generating the hypotheses which mechanism-level work then tests. To assess whether LLMs realize important forms of shared agency, trustworthiness, and the like, put them to the test: observe system-level behavior across environments, and use that to isolate features of interest and to design tests which help isolate further features or performance bearing on \ref{CQ} \citep{freiesleben2025benchmarking}.

We take our proposed focus on ecologically sensitive behavioral analysis to constitute the beginnings of a research program for understanding LLMs. We are not the only ones. \citep{weidinger_toward_2025} articulate the need for a comprehensive science of evaluation for generative AI models\textemdash a science that affords precisely the kinds of considerations which constitute severe tests. \citep{jackson2025ai} sketch a research program of AI behavioral science, precisely what is needed to help us identify core features of system-level behavior across contexts. Such a research program will need to center ecologically sensitive behavioral analysis.

\section*{Acknowledgments}
The authors which to thank audiences at the Cognition, Agency and Intelligence Center (CAIC) at Purdue University, the Knowledge Lab at the University of Chicago, and anonymous reviewers for their helpful feedback on earlier versions of this paper. This work was also made possible by generous support from Princeton University AI and Society, the Center for Information Technology Policy, and a grant (G-2025-79234) from the Alfred P. Sloan Foundation.

\bibliography{aaai2027}


\end{document}